\documentclass[letterpaper, 10 pt, conference]{ieeeconf}

\IEEEoverridecommandlockouts
\usepackage{amsmath}
\usepackage{amssymb}
\usepackage{bm}
\usepackage{graphicx}
\usepackage{booktabs}

\title{\LARGE \bf
Tube Certified Motion Planning with Bounded Disturbances via Graphs of Convex Sets}

\author{Zhiheng Lai, Yu Chen, Xiao Yu, and Xiang Yin%
\thanks{This work was supported by the National Natural Science Foundation of
China (62061136004, 62173226, 61833012).}%
\thanks{Zhiheng Lai, Yu Chen, and Xiang Yin are with School of Automation
\& Intelligent Sensing, Shanghai Jiao Tong University, Shanghai 200240,
China. Xiao Yu is with Institute of Artificial Intelligence, Xiamen
University, Xiamen, China.
{\tt \{laizhihengfzyzsjtu, yuchen26, yinxiang\}@sjtu.edu.cn,
xiaoyu@xmu.edu.cn}.}}

\begin{document}

\maketitle
\thispagestyle{empty}
\pagestyle{empty}

\begin{abstract}
We study the robust motion planning problem under bounded disturbances with
limits on states and actuator inputs. We formulate planning as a shortest-path
problem over a graph of convex sets to combine efficient route search with
robust trajectory optimization. We bound tracking errors using a time-varying
polyhedral error tube. Given a feedback controller, the planner jointly
optimizes the reference state trajectory, feedforward input, and offsets
defining this tube. Using region-specific disturbance bounds, we express
tube propagation and robust collision avoidance conditions as convex
constraints on B\'ezier control points.
The formulation covers linear systems and nonlinear systems whose
nominal dynamics admit exact feedback linearization.
Under the stated assumptions, a feasible solution of the mixed-integer
formulation certifies
collision-free closed-loop execution within state and actuator limits for
every admissible disturbance. We evaluate the method on planar benchmarks
and in quadrotor and UR3 simulations. The results show efficient
planning and safe execution on long-horizon tasks in cluttered environments.
\end{abstract}

\section{Introduction}
\label{sec:intro}

Safe motion planning in cluttered environments requires avoiding collisions
while satisfying state and input constraints. We consider a robot that
follows a planned reference trajectory using feedback control. In the
presence of disturbances, constraint satisfaction along the reference does
not by itself guarantee safe execution. Disturbances can cause deviations
from the reference, while feedback corrections can drive the actual control
inputs beyond actuator limits. Robust motion planning must therefore account
for both tracking errors and feedback corrections when selecting routes and
optimizing trajectories. A key challenge is to incorporate these requirements
while maintaining computational tractability, particularly over long planning
horizons.

Optimization-based approaches provide a common framework for motion
planning under dynamics and collision constraints~\cite{lopez2019dynamic}.
Mixed-integer formulations encode obstacle avoidance through
disjunctive constraints~\cite{fan2022controller} or assignments of
trajectory segments to collision-free convex
regions~\cite{deits2015efficient}.
Time-discretized formulations optimize motion over discrete planning
steps~\cite{fan2022controller,singh2023feedback}, whereas piecewise-linear (PWL) formulations
optimize waypoint positions and time stamps~\cite{chen2021scalable}.
Both can become computationally demanding as the numbers of steps or
segments and obstacle constraints increase.

To structure the discrete choices involved in route selection,
graphs of convex sets (GCS) formulations associate collision-free convex regions
with graph vertices and admissible transitions with edges.
Convex sets of trajectory parameters are attached to the vertices,
allowing route selection and trajectory optimization to be formulated
jointly as a shortest-path problem~\cite{marcucci2024,marcucci2023}.
GCS-based methods have shown favorable computational performance
across cluttered environments, high-dimensional systems, and
long-horizon planning
tasks~\cite{marcucci2023,natarajan2024implicit,chen2026stlgcs}.
The GCS formulation uses a strong convex relaxation to guide
candidate-path recovery, followed by trajectory optimization on the
recovered paths, reducing reliance on expensive combinatorial
search~\cite{marcucci2024,marcucci2023}.
However, closed-loop constraint satisfaction under bounded disturbances
remains a challenge in GCS-based planning.
When reference states and inputs do not exactly satisfy the nominal
dynamics, the resulting residual is an additional source of tracking
error.
We seek to account for both effects while retaining the scalability
of GCS planning.

Our contributions are summarized as follows:

\begin{itemize}
\item We formulate robust motion planning as a GCS shortest-path problem
that jointly selects the route and optimizes the reference trajectory,
feedforward input, and a time-varying polyhedral error tube.

\item We derive sufficient tube-propagation and constraint-tightening
conditions that account for region-dependent disturbance bounds and
reference dynamics residuals. B\'ezier parameterizations of the reference
trajectory, feedforward input, and tube offsets yield sufficient convex
control-point constraints that enforce these conditions throughout each segment.
If the initial tracking error lies in the tube, the tracking error remains
in it throughout the segment, while the closed-loop state and input satisfy
the collision-avoidance, state, and input constraints.

\item We establish source, transition, and target conditions that transfer
tube containment between segments and enforce terminal goal containment.
Every source-to-target solution satisfying the vertex and edge
constraints therefore guarantees collision avoidance, state and input
constraint satisfaction, and terminal goal attainment for every
admissible disturbance.

\item We evaluate computational scalability and closed-loop safety in
planar environments, quadrotor window mazes, and a UR3 reaching task.
Runtime comparisons assess online planning time against
optimization-based baselines, while paired simulations compare our
planner with nominal GCS under matched feedback gains and
time-indexed disturbance draws.
\end{itemize}

\subsection{Related Works}

A common approach in GCS-based motion planning is to parameterize
reference trajectories as piecewise B\'ezier
curves~\cite{marcucci2023,kurtz2023temporal,chen2026stlgcs}.
For differentially flat systems, a sufficiently smooth flat-output
trajectory and its time derivatives determine the nominal state and
input references~\cite{fliess1995flatness}.
Recent extensions address dynamic feasibility beyond flatness-based
planning and explore the connection between planning and feedback execution.
Graphs of trajectory bundles iteratively reduce dynamic infeasibility
using sampled local dynamics approximations for nonlinear and black-box
systems~\cite{verhagen2026bundles}, without guaranteeing convergence to a
dynamically feasible trajectory.
In our formulation, reference dynamics residuals are explicitly accounted
for in a time-varying error tube.
STL-GCS couples temporal-logic planning with
control barrier function (CBF)-based feedback and establishes conditional forward
invariance~\cite{decarli2026stlgcs}.
Its planning feasibility, however, does not guarantee online
safety-filter feasibility or constraint satisfaction under bounded disturbances.
In contrast, our planning constraints jointly account for error evolution
and feedback input requirements, providing sufficient conditions for
closed-loop safety.

To address closed-loop constraint satisfaction during planning, existing
methods incorporate certified tracking-error bounds into reference trajectory
planning~\cite{herbert2017fastrack,singh2023feedback}.
Tracking-error bounds are used to inflate obstacles~\cite{herbert2017fastrack},
while bounds on feedback corrections tighten nominal input
constraints~\cite{singh2023feedback}.
Given a tracking certificate, B\'ezier reachable polytopes provide
sufficient linear conditions on the control points for continuous-time
satisfaction of constraints on projected states and actual
inputs~\cite{csomayshanklin2025certificates}
and support graph-based planning with model predictive control
refinement~\cite{csomayshanklin2024reachable}.
Time-varying tubes allow the tracking margin to evolve along the
trajectory.
Contraction analysis provides time-varying tracking
bounds~\cite{singh2023feedback}, while tube MPC can optimize tube
parameters jointly with nominal motion~\cite{lopez2019dynamic}.
Polyhedral formulations parameterize these tubes through facet
offsets~\cite{villanueva2024configuration} or vertex
trajectories~\cite{feng2019minmax}.
Building on these ideas, we embed tube propagation and constraint
tightening into the convex sets used for GCS planning.

\section{Preliminaries}
\label{sec:prelim}

\noindent\textbf{Notation:} $\|\cdot\|$ and $\|\cdot\|_2$ denote the Euclidean norm, and $\|\cdot\|_\infty$ the maximum norm. For matrices, $\|\cdot\|_2$ denotes the induced Euclidean norm. Vector inequalities and the positive-part operator $[\cdot]_+$ are componentwise.

\subsection{System and Disturbance Model}
\label{sec:system_model}

We first develop the formulation for systems with linear nominal dynamics.
Nonlinear systems whose nominal dynamics admit exact feedback linearization
are treated in Section~\ref{sec:nonlinear}.
Consider the disturbed system
\begin{equation}
\dot{\boldsymbol x}
=\boldsymbol A\boldsymbol x+\boldsymbol B\boldsymbol u
+\boldsymbol D\boldsymbol w,
\qquad \boldsymbol p=\boldsymbol C\boldsymbol x.
\label{eq:sys}
\end{equation}
Here $\boldsymbol x\in\mathbb R^n$ is the state,
$\boldsymbol u\in\mathbb R^m$ is the control input, and
$\boldsymbol w\in\mathbb R^{d_w}$ is the disturbance.
The matrices $\boldsymbol A$, $\boldsymbol B$, $\boldsymbol C$ and
$\boldsymbol D$ are known and constant with appropriate dimensions.
The matrix $\boldsymbol C$ maps the state $\boldsymbol x$ to the output
$\boldsymbol p\in\mathbb R^{d_p}$, in which collision-avoidance and goal
constraints are expressed.

For a horizon $H>0$, let $\mathcal W$ be the admissible class of
disturbance fields
$\boldsymbol w:\mathbb R^{d_p}\times[0,H]\to\mathbb R^{d_w}$,
measurable in time.
The disturbance in \eqref{eq:sys} is given by the field evaluated
along the output trajectory, $\boldsymbol w(\boldsymbol p(t),t)$.
The dependence on $\boldsymbol p$ allows us to model spatially varying
disturbances, such as wind fields, and use region-dependent bounds in planning.
A known function
$\bar w:\mathbb R^{d_p}\to\mathbb R_{\ge0}$
provides a common spatial upper bound for the admissible disturbance fields:
\begin{equation}
\begin{gathered}
\|\boldsymbol w(\boldsymbol p,t)\|\le\bar w(\boldsymbol p),\\
\forall\boldsymbol p\in\mathbb R^{d_p},\quad
t\in[0,H],\quad\boldsymbol w\in\mathcal W.
\end{gathered}
\label{eq:disturbance_envelope}
\end{equation}

Given a reference $\bar{\boldsymbol x}$ and feedforward input
$\bar{\boldsymbol u}$, we apply
\begin{equation}
\boldsymbol u=\bar{\boldsymbol u}
-\boldsymbol K(\boldsymbol x-\bar{\boldsymbol x})
\label{eq:feedback}
\end{equation}
where $\boldsymbol K$ is a fixed feedback gain chosen
so that $\boldsymbol F\mathrel{:=}\boldsymbol A-\boldsymbol B\boldsymbol K$
is Hurwitz.
On $[0,t_f]$, $\bar{\boldsymbol x}$ is continuous and piecewise $C^1$,
and $\bar{\boldsymbol u}$ is piecewise continuous with finitely many
discontinuities.
For each $\boldsymbol w\in\mathcal W$, let
$\boldsymbol x_w$ denote a Carath\'eodory solution of \eqref{eq:sys}
under \eqref{eq:feedback} with initial state $\boldsymbol x_0$, and let
$\boldsymbol u_w$ denote the corresponding input.

\subsection{Bézier Curves}
\label{sec:bezier}

A degree-$N$ Bézier curve $\boldsymbol c:[0,1]\to\mathbb R^{d_c}$, with $N\ge1$,
is represented as
\begin{equation}
\boldsymbol c(s)=\sum_{k=0}^{N}
\boldsymbol c_k\,\mathrm{B}_{N,k}(s),
\qquad s\in[0,1]
\label{eq:bezier}
\end{equation}
where $\boldsymbol c_k\in\mathbb R^{d_c}$ are the control points and
\begin{equation}
\mathrm{B}_{N,k}(s)\mathrel{:=}\binom{N}{k}s^k(1-s)^{N-k},
\qquad k=0,\ldots,N
\label{eq:bernstein}
\end{equation}
are the Bernstein basis polynomials.

The curve interpolates its first and last control points,
$\boldsymbol c(0)=\boldsymbol c_0$ and
$\boldsymbol c(1)=\boldsymbol c_N$.
Since the Bernstein basis polynomials are nonnegative and sum
to one on $[0,1]$, $\boldsymbol c(s)$ lies in the convex hull
of its control points.
Consequently, imposing $\boldsymbol Q\boldsymbol c_k\le\boldsymbol d$
for $k=0,\ldots,N$ guarantees
$\boldsymbol Q\boldsymbol c(s)\le\boldsymbol d$
for every $s\in[0,1]$.

The derivative $d\boldsymbol c/ds$ has a degree-$(N-1)$
Bézier representation with control points
$N(\boldsymbol c_{k+1}-\boldsymbol c_k)$,
$k=0,\ldots,N-1$.
On a segment $[t_v,t_v+T_v]$ with fixed $T_v>0$,
set $s=(t-t_v)/T_v$.
Scaling these derivative control points by $1/T_v$ and
elevating to degree $N$ yields the control points of
the physical-time derivative $T_v^{-1}d\boldsymbol c/ds$.
We denote this linear map on the original control-point
sequence by $\mathcal D_v$ and its outputs by
$(\mathcal D_v\boldsymbol c)_k$, $k=0,\ldots,N$.

\subsection{Graphs of Convex Sets}
\label{sec:gcs}

A GCS is a directed graph $\mathcal G=(\mathcal V,\mathcal E)$ with a convex set $\mathcal K_v$ at each vertex and a convex coupling set $\mathcal K_e\subseteq\mathcal K_i\times\mathcal K_j$ and convex cost $l_e:\mathcal K_e\to\mathbb R_{\ge0}$ at each edge $e=(i,j)$~\cite{marcucci2024}.
For source and target vertices $\sigma,\tau$, let $\mathcal P_{\sigma,\tau}$ be the set of paths from $\sigma$ to $\tau$ with distinct vertices and $\mathcal E_\pi$ denote the edges of path $\pi$.
Let $\boldsymbol\theta_v$ be the variable at vertex $v$. The GCS shortest-path
problem is
\begin{subequations}
\label{eq:gcs}
\begin{align}
\min_{\pi,\,\{\boldsymbol\theta_v\}_{v\in\pi}}\quad & \sum_{e=(i,j)\in\mathcal E_\pi} l_e(\boldsymbol\theta_i,\boldsymbol\theta_j)\\
\text{s.t.}\quad & \pi\in\mathcal P_{\sigma,\tau},\\
& \boldsymbol\theta_v\in\mathcal K_v,\quad \forall\,v\in\pi,\\
& (\boldsymbol\theta_i,\boldsymbol\theta_j)\in\mathcal K_e,\quad \forall\,e=(i,j)\in\mathcal E_\pi.
\end{align}
\end{subequations}
Problem~\eqref{eq:gcs} admits an exact mixed-integer convex formulation
(MICP)~\cite{marcucci2024}. Although the problem is NP-hard in general,
this formulation often yields a tight convex relaxation in
practice~\cite{marcucci2023,marcucci2024}. Candidate paths are extracted
from the relaxed path-selection variables, and the continuous parameters
are then optimized on each fixed path~\cite{marcucci2023}.

\section{Problem Formulation}
\label{sec:problem}

We consider the robust motion planning problem for a robot operating under
bounded disturbances and subject to collision avoidance, state, and input
constraints. The objective is to compute a motion plan whose closed-loop
execution satisfies these constraints and reaches the goal for
every admissible disturbance.
The problem is formally stated as follows.

\newtheorem{motionproblem}{\normalfont\bfseries Problem}
\begin{motionproblem}[Robust Motion Planning]
\itshape
Let the state and input constraint sets $\mathcal X\subseteq\mathbb R^n$
and $\mathcal U\subseteq\mathbb R^m$ be nonempty compact convex polytopes.
Given an initial state $\boldsymbol x_0\in\mathcal X$, a planning horizon
$H>0$, a collision-free set $\mathcal F\subseteq\mathbb R^{d_p}$
in the output space accounting for the robot's geometry, a nonempty
closed convex goal polytope $\mathcal T\subseteq\mathcal F$,
and a cost functional $J$, find a reference trajectory
$\bar{\boldsymbol x}$, a feedforward input $\bar{\boldsymbol u}$,
and a completion time $t_f\in(0,H]$, with a well-defined closed loop
on $[0,t_f]$ for every $\boldsymbol w\in\mathcal W$.
The desired plan solves the following optimization problem:
\begin{align}
  &\min_{\bar{\boldsymbol x},\,\bar{\boldsymbol u},\,0<t_f\le H}\quad
    J(\bar{\boldsymbol x},\bar{\boldsymbol u},t_f) \notag\\
  &\text{s.t.}\quad\left.
    \begin{aligned}
    &\boldsymbol C\boldsymbol x_w(t)\in\mathcal F\\
    &(\boldsymbol x_w(t),\boldsymbol u_w(t))\in\mathcal X\times\mathcal U
    \end{aligned}
    \right\}\quad
    \begin{gathered}
    \forall t\in[0,t_f]\\
    \forall\boldsymbol w\in\mathcal W
    \end{gathered}
    \label{eq:safety}\\
  &\phantom{\text{s.t.}\quad}\boldsymbol C\boldsymbol x_w(t_f)\in\mathcal T\quad
    \forall\boldsymbol w\in\mathcal W.
    \label{eq:goal}
\end{align}
\end{motionproblem}

\section{A Polyhedral Error Tube on One Segment}
\label{sec:tubes}

In this section, we consider a single convex collision-free polytope
$\mathcal S\subseteq\mathcal F$ in the output space and a single
time interval $[t_a,t_b]\subseteq[0,H]$.
Section~\ref{sec:regional_data} derives the tracking-error dynamics
and introduces the tube representation and regional bounds.
Section~\ref{sec:continuous_tubes} uses these data to formulate
propagation and constraint-tightening conditions and prove that
an error initially inside the tube remains inside it.

\subsection{Error Dynamics and Tube Representation}
\label{sec:regional_data}

For the selected collision-free polytope $\mathcal S$, we define
the associated state domain
\begin{equation}
\Omega=\{\boldsymbol x\in\mathcal X:\boldsymbol C\boldsymbol x\in\mathcal S\}.
\label{eq:region_domain}
\end{equation}
Let $\boldsymbol g_t(\boldsymbol x)
=\boldsymbol D\boldsymbol w(\boldsymbol C\boldsymbol x,t)$.
We suppress the dependence of $\boldsymbol g_t$ on $\boldsymbol w$
in the notation. Substituting the tracking law
\eqref{eq:feedback} and differentiating
$\boldsymbol e\mathrel{:=}\boldsymbol x-\bar{\boldsymbol x}$, we obtain
\begin{equation}
\begin{aligned}
\dot{\boldsymbol e}&=\boldsymbol F\boldsymbol e+\boldsymbol\zeta+
\boldsymbol g_t(\boldsymbol x),\qquad \boldsymbol F=\boldsymbol A-\boldsymbol B\boldsymbol K,\\
\boldsymbol\zeta&\mathrel{:=}\boldsymbol A\bar{\boldsymbol x}+
\boldsymbol B\bar{\boldsymbol u}-\dot{\bar{\boldsymbol x}}.
\end{aligned}
\label{eq:error}
\end{equation}
The reference dynamics residual $\boldsymbol\zeta$ captures mismatch between the reference
derivative and the nominal dynamics, which drives tracking error even
without disturbances.

To parameterize the error tube, we choose a matrix
$\boldsymbol L\in\mathbb R^{m_L\times n}$ whose rows positively
span $\mathbb R^n$.
These rows fix the face normals of the polyhedral error tube.
The planner chooses the offset vector $\boldsymbol b(t)$ defining its cross-section,
\begin{equation}
\mathcal E(\boldsymbol b)=\{\boldsymbol e:\boldsymbol L\boldsymbol e\le
\boldsymbol b\},\qquad \boldsymbol b\ge0 .
\label{eq:poly_tube}
\end{equation}
The cross-section is compact and contains the origin.
To derive a condition for tube propagation, we examine the scalar
$\boldsymbol L_j\boldsymbol e$ for each row $\boldsymbol L_j$ of $\boldsymbol L$.
Its rate of change is $\boldsymbol L_j\dot{\boldsymbol e}$,
whose linear contribution is $\boldsymbol L_j\boldsymbol F\boldsymbol e$
by \eqref{eq:error}.
We bound this contribution on active faces in terms of
$\boldsymbol b$ by choosing a comparison matrix
$\boldsymbol H_c$ satisfying~\cite{castelan1993invariant,alaoui2026algebraic}
\begin{equation}
\boldsymbol L\boldsymbol F=\boldsymbol H_c\boldsymbol L,\qquad
(H_c)_{jk}\ge0\quad(j\ne k).
\label{eq:comparison}
\end{equation}
At an active face $j$, $\boldsymbol L_j\boldsymbol e=b_j$.
For $k\ne j$, the Metzler property lets us bound
$(H_c)_{jk}\boldsymbol L_k\boldsymbol e$ by $(H_c)_{jk}b_k$.
Thus $\boldsymbol L_j\boldsymbol F\boldsymbol e\le(\boldsymbol H_c\boldsymbol b)_j$
on that face.
The disturbance term in \eqref{eq:error} contributes
$\boldsymbol L_j\boldsymbol g_t(\boldsymbol x)$ to the same rate.
For the selected region, we bound this contribution to each tube face
by a vector $\boldsymbol d$ satisfying
\begin{equation}
\begin{gathered}
\boldsymbol L\boldsymbol g_t(\boldsymbol x)\le\boldsymbol d,\\
\forall\boldsymbol x\in\Omega,\quad t\in[0,H],\quad
\boldsymbol w\in\mathcal W.
\end{gathered}
\label{eq:disturbance_faces}
\end{equation}
These bounds are computed over the entire regional state domain
$\Omega$ using the admissible disturbance model.

We use the tube representation to account for tracking error
when enforcing the region, state, and input constraints.
Substituting $\boldsymbol x=\bar{\boldsymbol x}+\boldsymbol e$
and $\boldsymbol u=\bar{\boldsymbol u}-\boldsymbol K\boldsymbol e$
into these constraints produces error terms of the form
$\boldsymbol c^\top\boldsymbol e$, where $\boldsymbol c$ is
determined by the corresponding constraint.
For each required direction $\boldsymbol c$, we choose a fixed
nonnegative multiplier $\boldsymbol\eta_c$ satisfying
$\boldsymbol L^\top\boldsymbol\eta_c=\boldsymbol c$;
positive spanning guarantees that such a multiplier exists.
This gives
\begin{equation}
\boldsymbol c^\top\boldsymbol e=\boldsymbol\eta_c^\top\boldsymbol L\boldsymbol e
\le\boldsymbol\eta_c^\top\boldsymbol b
\quad\forall\boldsymbol e\in\mathcal E(\boldsymbol b).
\label{eq:support}
\end{equation}

\subsection{Tube Containment and Constraint Satisfaction}
\label{sec:continuous_tubes}

We seek conditions that keep the tracking error inside the tube
and ensure state and input constraint satisfaction.
The analysis relies on the following assumptions.

\newtheorem{tubeassumption}{\normalfont\bfseries Assumption}
\begin{tubeassumption}
\itshape
\label{ass:tube}
\leavevmode
\begin{enumerate}
\item\label{ass:tube-comparison}
The rows of $\boldsymbol L$ positively span $\mathbb R^n$, and
$\boldsymbol H_c$ satisfies \eqref{eq:comparison}.
\label{ass:tube-support}
For each required constraint direction $\boldsymbol c$, the multiplier
satisfies $\boldsymbol\eta_c\ge0$ and
$\boldsymbol L^\top\boldsymbol\eta_c=\boldsymbol c$.
\item\label{ass:tube-disturbance}
For some $r>0$, let $\mathcal X_r=\mathcal X\oplus r\mathbb B_n$,
where $\mathbb B_n$ is the
closed Euclidean unit ball. On the output domain $\boldsymbol C\mathcal X_r$,
the spatial envelope satisfies $\bar w(\boldsymbol p)\le W<\infty$,
and every admissible disturbance field is Lipschitz continuous in
$\boldsymbol p$ with a common constant $L_w$, uniformly in time.
The regional bound $\boldsymbol d$ satisfies
\eqref{eq:disturbance_faces} on $\Omega$.
\end{enumerate}
\end{tubeassumption}

\noindent\textbf{Tube propagation.}
On each tube face, we require the outward normal velocity of
the tracking error to be no greater than that of the moving boundary.
Motivated by the comparison theorem in~\cite[Thm.~1]{harwood2018affine},
we express this requirement as
$\boldsymbol L_j\dot{\boldsymbol e}\le\dot b_j$
for each $\boldsymbol w\in\mathcal W$ and almost every
$t\in[t_a,t_b]$, at every point of each tube face $j$.
For states in $\Omega$, the comparison relation
\eqref{eq:comparison} and the disturbance bound
\eqref{eq:disturbance_faces} allow us to enforce this condition
with a strict margin.
Choose $\boldsymbol\varepsilon\in\mathbb R_{>0}^{m_L}$.
For the planned curves
$(\bar{\boldsymbol x},\bar{\boldsymbol u},\boldsymbol b)$,
we impose
\begin{equation}
\dot{\boldsymbol b}\ge\boldsymbol H_c\boldsymbol b+
\boldsymbol L\boldsymbol\zeta+\boldsymbol d+\boldsymbol\varepsilon.
\label{eq:propagation}
\end{equation}
This gives
$\boldsymbol L_j\dot{\boldsymbol e}\le\dot b_j-\varepsilon_j$
on face $j$ whenever $\boldsymbol x\in\Omega$.

\noindent\textbf{Constraint tightening.}
The disturbance bound used in \eqref{eq:propagation} is valid
on $\Omega$.
To apply it to every error allowed by the tube, we require
the state tube
$\bar{\boldsymbol x}(t)+\mathcal E(\boldsymbol b(t))$
to lie in $\Omega$.
We also tighten the input constraints to accommodate the
feedback correction $-\boldsymbol K\boldsymbol e$.
For every defining inequality
$\boldsymbol a_p^\top\boldsymbol p\le h_p$ of $\mathcal S$,
$\boldsymbol a_x^\top\boldsymbol x\le h_x$ of $\mathcal X$, and
$\boldsymbol g^\top\boldsymbol u\le h^u$ of $\mathcal U$, we impose
\begin{equation}
\begin{aligned}
\boldsymbol a_p^\top\boldsymbol C\bar{\boldsymbol x}
+\boldsymbol\eta_{C^\top a_p}^\top\boldsymbol b
+\|\boldsymbol a_p\|\delta_{\rm geom}&\le h_p,\\
\boldsymbol a_x^\top\bar{\boldsymbol x}
+\boldsymbol\eta_{a_x}^\top\boldsymbol b&\le h_x,\\
\boldsymbol g^\top\bar{\boldsymbol u}
+\boldsymbol\eta_{-K^\top g}^\top\boldsymbol b&\le h^u.
\end{aligned}
\label{eq:tightening}
\end{equation}
Here $\delta_{\rm geom}\ge0$ reserves additional clearance at each region
face. Applying \eqref{eq:support} to the three rows gives
\begin{equation}
\begin{aligned}
\bar{\boldsymbol x}(t)+\mathcal E(\boldsymbol b(t))&\subseteq\Omega,\\
\bar{\boldsymbol u}(t)-\boldsymbol K\mathcal E(\boldsymbol b(t))
&\subseteq\mathcal U .
\end{aligned}
\label{eq:candidate}
\end{equation}

\newtheorem{tubelemma}{\normalfont\bfseries Lemma}

The inclusions in \eqref{eq:candidate} ensure constraint satisfaction
whenever the tracking error lies in the tube. We now show that an error
initially inside the tube remains inside it under \eqref{eq:error}.

\begin{tubelemma}[Continuous-time tube containment]
\itshape
\label{lem:containment}
Under Assumption~\ref{ass:tube}, let $\bar{\boldsymbol x}$ and
$\boldsymbol b\ge0$ be continuously differentiable and $\bar{\boldsymbol u}$
continuous on $[t_a,t_b]$. If the curves satisfy
\eqref{eq:propagation}--\eqref{eq:tightening} there and
$\boldsymbol L\boldsymbol e(t_a)\le\boldsymbol b(t_a)$, then,
for every $\boldsymbol w\in\mathcal W$, the tracking error governed by \eqref{eq:error}
lies in $\mathcal E(\boldsymbol b(t))$ throughout the solution's interval
of existence within $[t_a,t_b]$.
\end{tubelemma}

\noindent\textit{Proof.}
The disturbance bound \eqref{eq:disturbance_faces} is valid
on $\Omega$, which contains the state tube by
\eqref{eq:candidate}.
We therefore compare the disturbance at the actual state with
its value at a nearest state in that tube, and use Lipschitz
continuity on $\mathcal X_r$ to control the difference near
the tube.

Under Assumption~\ref{ass:tube} and the disturbance model of
Section~\ref{sec:system_model}, $\boldsymbol g_t$ is measurable in time
and, on $\mathcal X_r$, bounded by $\|\boldsymbol D\|_2W$
and Lipschitz with constant
$L_g\mathrel{:=}\|\boldsymbol D\|_2L_w\|\boldsymbol C\|_2$.
These constants are independent of time and the disturbance realization.

To quantify violations of the tube inequalities, we define
$\boldsymbol z=\boldsymbol L\boldsymbol e-\boldsymbol b$
and $q=\|[\boldsymbol z]_+\|_\infty$.
Here $z_j$ is the signed residual of the $j$th face inequality,
and $q$ is the largest positive residual.
For the fixed matrix $\boldsymbol L$, Hoffman's error
bound~\cite{hoffman1952} gives a constant $h_L>0$ such that
\begin{equation}
\operatorname{dist}(\boldsymbol e,\mathcal E(\boldsymbol b))
\le h_L\|[\boldsymbol L\boldsymbol e-\boldsymbol b]_+\|_\infty=h_Lq.
\label{eq:hoffman}
\end{equation}
The bound is uniform over the nonempty sets with $\boldsymbol b\ge0$,
including zero offsets. Choose a nearest
$\boldsymbol e_*\in\mathcal E(\boldsymbol b)$ and let
$\boldsymbol x_*=\bar{\boldsymbol x}+\boldsymbol e_*$.
By \eqref{eq:candidate}, $\boldsymbol x_*\in\Omega\subseteq\mathcal X$.
Whenever $h_Lq<r$, \eqref{eq:hoffman} places $\boldsymbol x$ in
$\mathcal X_r$ as well. Using the common Lipschitz constant
$L_g$ defined above,
\begin{equation}
\|\boldsymbol g_t(\boldsymbol x)-\boldsymbol g_t(\boldsymbol x_*)\|
\le L_g h_Lq .
\label{eq:disturbance_neighborhood}
\end{equation}
Applying \eqref{eq:disturbance_faces} at $\boldsymbol x_*$ gives
$\boldsymbol L\boldsymbol g_t(\boldsymbol x)\le
\boldsymbol d+\beta q\boldsymbol 1$, where
$\beta\mathrel{:=}h_LL_g\max_j\|\boldsymbol L_j\|$. Equations~\eqref{eq:error},
\eqref{eq:comparison}, and \eqref{eq:propagation} then yield, almost
everywhere,
\begin{equation}
\dot{\boldsymbol z}\le
\boldsymbol H_c\boldsymbol z+\beta q\boldsymbol 1-\boldsymbol\varepsilon .
\label{eq:near_tube}
\end{equation}

On every compact subinterval of the solution's interval of existence,
$q=\max\{0,z_1,\ldots,z_{m_L}\}$ is absolutely continuous.
At almost every time with $q>0$, the derivative of $q$ equals $\dot z_j$
for an active maximizing index $j$. For every such index, $z_j=q$,
and the nonnegative off-diagonal entries give $(\boldsymbol H_c\boldsymbol z)_j\le
q\sum_k(H_c)_{jk}$.
Since $q\ge0$, its derivative is zero almost everywhere on $\{q=0\}$.
Consequently, $\dot q\le\gamma q$ almost everywhere, with
$\gamma\mathrel{:=}\max\{0,\beta+\max_j\sum_k(H_c)_{jk}\}$.
The initial condition gives $q(t_a)=0$. Gronwall's inequality yields
$q=0$ while $h_Lq<r$. If a finite first exit occurred at $\tau$,
continuity would give $h_Lq(\tau)=r$, whereas Gronwall's inequality
and continuity give $q(\tau)=0$, a contradiction.
Thus $\boldsymbol L\boldsymbol e\le\boldsymbol b$
throughout the solution's interval of existence within $[t_a,t_b]$.
\hspace*{\fill}~\QEDopen

\section{Trajectory Optimization via Graphs of Convex Sets}
\label{sec:planning}

Section~\ref{sec:tubes} establishes conditions for tube containment
and constraint tightening on a single segment.
We encode these segment conditions in GCS vertices and enforce
initial containment at transitions through graph edges.
After formulating the GCS problem, we establish closed-loop
feasibility and extend the method to nonlinear systems.

\subsection{Bézier Parameterization and Constraints}
\label{sec:transcription}
We construct convex sets for GCS vertices using sufficient Bézier
coefficient conditions for tube propagation and constraint tightening.
We choose a finite collection of collision-free
polytopes $\mathcal S_i\subseteq\mathcal F$ and define the associated
state domains $\Omega_i$ by \eqref{eq:region_domain}.
The polytopes may overlap and are constructed offline, either manually
in low dimensions or using algorithms such as C-IRIS~\cite{dai2024certified}
for robot configuration spaces.
For each region, we compute a disturbance-bound vector
$\boldsymbol d_i$ satisfying \eqref{eq:disturbance_faces}
on $\Omega_i$.
Each region--duration pair defines a vertex $v=(i,T_v)$,
whose tube-propagation constraints use $\boldsymbol d_i$.
We choose a finite set of positive durations. All segments
share $\boldsymbol K$, $\boldsymbol L$, and $\boldsymbol H_c$.
Fixing $T_v$ makes differentiation linear in the coefficients.
On $[t_v,t_v+T_v]$, we set
$s=(t-t_v)/T_v$ and represent the planned curves as
\begin{equation}
\begin{pmatrix}
\bar{\boldsymbol x}_v(t)\\
\bar{\boldsymbol u}_v(t)\\
\boldsymbol b_v(t)
\end{pmatrix}
=\sum_{k=0}^{N}
\begin{pmatrix}
\boldsymbol\chi_{v,k}\\
\boldsymbol\mu_{v,k}\\
\boldsymbol\rho_{v,k}
\end{pmatrix}\mathrm B_{N,k}(s).
\label{eq:segment_curves}
\end{equation}
The parameter vector $\boldsymbol\theta_v$ collects these coefficients,
the start time $t_v$, and a copy $\delta_v$ of the shared geometric margin.

Suppressing the vertex subscript, we define
$\boldsymbol\zeta_k=\boldsymbol A\boldsymbol\chi_k+
\boldsymbol B\boldsymbol\mu_k-(\mathcal D_v\boldsymbol\chi)_k$.
To enforce \eqref{eq:propagation}--\eqref{eq:tightening} throughout the
segment, we impose the following conditions for $k=0,\ldots,N$,
with the last three rows applied to all defining inequalities of
$\mathcal S_i$, $\mathcal X$, and $\mathcal U$, respectively:
\begin{equation}
\begin{gathered}
(\mathcal D_v\boldsymbol\rho)_k
\ge\boldsymbol H_c\boldsymbol\rho_k+
\boldsymbol L\boldsymbol\zeta_k+\boldsymbol d_i+\boldsymbol\varepsilon,\\
\boldsymbol a_p^\top\boldsymbol C\boldsymbol\chi_k
+\boldsymbol\eta_{C^\top a_p}^\top\boldsymbol\rho_k
+\|\boldsymbol a_p\|\delta_v\le h_p,\\
\boldsymbol a_x^\top\boldsymbol\chi_k+
\boldsymbol\eta_{a_x}^\top\boldsymbol\rho_k\le h_x,\\
\boldsymbol g^\top\boldsymbol\mu_k+
\boldsymbol\eta_{-K^\top g}^\top\boldsymbol\rho_k\le h^u.
\end{gathered}
\label{eq:node_constraints}
\end{equation}
For prescribed finite upper bounds
$\boldsymbol\rho_{\max}\in\mathbb R_{\ge0}^{m_L}$ and $\delta_{\max}\ge0$,
and a required margin $\delta_{\rm req}\in[0,\delta_{\max}]$,
we impose the following parameter bounds:
\begin{equation}
\begin{gathered}
0\le t_v\le H-T_v,\qquad
0\le\boldsymbol\rho_{v,k}\le\boldsymbol\rho_{\max},\\
0\le\delta_{\rm req}\le\delta_v\le\delta_{\max}.
\end{gathered}
\label{eq:node_bounds}
\end{equation}
The constraints in \eqref{eq:node_constraints}--\eqref{eq:node_bounds}
are affine in $\boldsymbol\theta_v$ and define a convex polytope
$\mathcal K_v$, with $\delta_{\rm req}\ge0$ specifying
the minimum output-space margin. The state and input rows bound the control
points in $\mathcal X$ and $\mathcal U$, respectively.
Taking convex combinations of the rows of \eqref{eq:node_constraints}
with Bernstein weights yields \eqref{eq:propagation}--\eqref{eq:tightening}
throughout the closed segment.

\subsection{GCS Construction and Solution}
\label{sec:gcs_solution}
We construct the GCS from the vertices defined in
Section~\ref{sec:transcription}, attaching $\mathcal K_v$ to
each vertex $v$ in \eqref{eq:gcs}.
We add source and target vertices $\sigma,\tau$ with singleton
convex sets, together with directed edges between
vertices in adjacent regions.

A source edge $\sigma\to v$ requires
\begin{equation}
t_v=0,\qquad
\boldsymbol L(\boldsymbol x_0-\boldsymbol\chi_{v,0})
\le\boldsymbol\rho_{v,0}.
\label{eq:source}
\end{equation}
For an ordinary edge $u\to v$, require
\begin{equation}
\begin{gathered}
t_v=t_u+T_u,\qquad
\boldsymbol\chi_{v,0}=\boldsymbol\chi_{u,N},\\
\boldsymbol\rho_{u,N}\le\boldsymbol\rho_{v,0},\qquad
\delta_u=\delta_v.
\end{gathered}
\label{eq:interface}
\end{equation}
The reference endpoints coincide, and the shared template $\boldsymbol L$
makes the outgoing tube a subset of the next initial tube. These conditions
transfer the entry bound of Lemma~\ref{lem:containment} to the next segment.
For smoother transitions, optional endpoint equalities can enforce
feedforward continuity or higher-order reference continuity.
For every defining inequality $\boldsymbol a_G^\top\boldsymbol p\le h_G$ of $\mathcal T$,
a terminal edge $v\to\tau$ imposes
\begin{equation}
\begin{gathered}
\boldsymbol a_G^\top\boldsymbol C\boldsymbol\chi_{v,N}
+\boldsymbol\eta_{C^\top a_G}^\top\boldsymbol\rho_{v,N}\le h_G,\\
t_v+T_v\le H.
\end{gathered}
\label{eq:terminal}
\end{equation}

For a source-to-target path $\pi=(\sigma,v_1,\ldots,v_M,\tau)$ with $M\ge1$, let
$\pi_{\rm m}=(v_1,\ldots,v_M)$ be its subsequence of vertices representing
trajectory segments.
We use the following convex objective on each fixed path:
\begin{equation}
\begin{aligned}
J_\pi\mathrel{:=}{}&\sum_{v\in\pi_{\rm m}}
  \bigl[L_v+\eta D_v^{\rm res}+c_TT_v\bigr]\\
 &+\kappa_\sigma(\delta_{\max}-\delta_{\rm geom}).
\end{aligned}
\label{eq:path_cost}
\end{equation}
The control polygon of the reference output curve $\boldsymbol C\bar{\boldsymbol x}_v$ has length
$L_v\mathrel{:=}\sum_{k=0}^{N-1}\|\boldsymbol C(\boldsymbol\chi_{v,k+1}-
\boldsymbol\chi_{v,k})\|$, which provides an upper bound on
the curve's arc length~\cite[Eq.~(4)]{marcucci2023}. The residual cost
$D_v^{\rm res}\mathrel{:=}\frac{T_v}{N+1}\sum_{k=0}^N\|\boldsymbol\zeta_{v,k}\|_2$
bounds the integrated residual norm by convexity and
$\int_0^1\mathrm B_{N,k}(s)\,ds=1/(N+1)$. The weights satisfy
$\eta,\kappa_\sigma>0$ and $c_T\ge0$. Each vertex representing a trajectory
segment charges its cost on its outgoing edge, including the terminal edge. The source edge
charges the shared clearance term once, using $\delta_{v_1}=\delta_{\rm geom}$.

With these costs and constraints, we solve the GCS convex relaxation and
extract candidate paths. On each path, minimizing $J_\pi$ subject to the
original vertex and edge constraints can be formulated as a second-order
cone program (SOCP).
A feasible solution of this SOCP returns
$(\bar{\boldsymbol x},\bar{\boldsymbol u},\boldsymbol b,t_f)$,
where $t_f=\sum_{v\in\pi_{\rm m}}T_v$.
We set $t_\ell=\sum_{a<\ell}T_{v_a}$ and $t_{M+1}=t_f$.
We concatenate the segment curves \eqref{eq:segment_curves} on
$[t_\ell,t_{\ell+1})$ and take the last segment's terminal values at $t_f$.
This yields right-continuous feedforward and tube bounds, and the endpoint
equalities in \eqref{eq:interface} ensure a continuous reference.

\subsection{Robust Feasibility of the Planned Trajectory}
\label{sec:planned_feasibility}

\begin{figure*}[t]
\centering
\includegraphics[width=.96\textwidth]{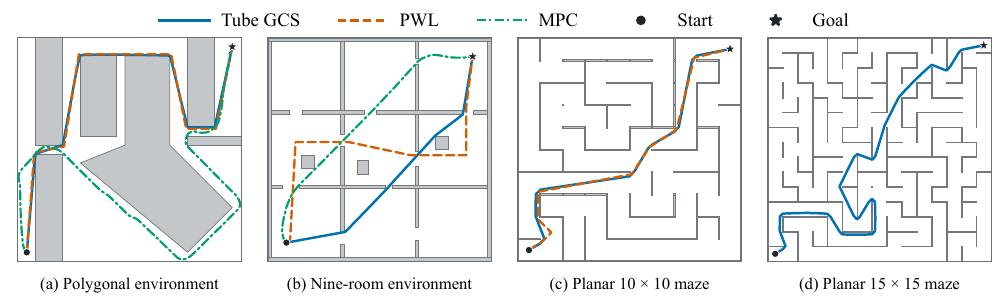}
\caption{Planar environments and planned trajectories. (a) Polygonal environment, (b) nine-room warehouse, and (c)--(d) randomized mazes. Routes returned by successful planning runs are shown. Table~\ref{tab:experiment-runtime} identifies unavailable solutions.}
\label{fig:experiments-planar}
\end{figure*}

\newtheorem{tubetheorem}{\normalfont\bfseries Theorem}

We now use Lemma~\ref{lem:containment} and the constraints linking consecutive segments
to establish closed-loop feasibility.

\begin{tubetheorem}[Finite-horizon robust feasibility]
\itshape
\label{thm:robust}
Consider the model in Section~\ref{sec:system_model} and suppose
Assumption~\ref{ass:tube} holds for each selected region.
Let $\pi=(\sigma,v_1,\ldots,v_M,\tau)\in\mathcal P_{\sigma,\tau}$
be a path whose vertex parameters satisfy
\eqref{eq:node_constraints}--\eqref{eq:terminal}.
Suppose the reconstructed plan is executed from $\boldsymbol x_0$
under the feedback law \eqref{eq:feedback}, with segment-boundary
values defined as in Section~\ref{sec:gcs_solution}.
Then, for every $\boldsymbol w\in\mathcal W$, the resulting
closed-loop system admits a unique Carath\'eodory solution
$\boldsymbol x_w$ on $[0,t_f]$, where
$t_f=\sum_{\ell=1}^M T_{v_\ell}\le H$.
This solution and its corresponding input $\boldsymbol u_w$
satisfy, for all $t\in[0,t_f]$,
\begin{equation}
\begin{gathered}
\boldsymbol x_w(t)-\bar{\boldsymbol x}(t)\in\mathcal E(\boldsymbol b(t)),\\
\boldsymbol C\boldsymbol x_w(t)\in\mathcal F,\qquad
\boldsymbol x_w(t)\in\mathcal X,\qquad
\boldsymbol u_w(t)\in\mathcal U.
\end{gathered}
\label{eq:robust_conclusion}
\end{equation}
Moreover, $\boldsymbol C\boldsymbol x_w(t_f)\in\mathcal T$.
\end{tubetheorem}

\noindent\textit{Proof.}
The source and edge equalities determine the segment start times $t_\ell$.
By Section~\ref{sec:transcription}, the coefficient inequalities imply
\eqref{eq:propagation}--\eqref{eq:tightening}, hence the inclusions
\eqref{eq:candidate}, on each closed segment.

Fix $\boldsymbol w\in\mathcal W$ and consider the state dynamics
\eqref{eq:sys} under the feedback law \eqref{eq:feedback}.
By item~\ref{ass:tube-disturbance} of Assumption~\ref{ass:tube} and the piecewise-polynomial reference
and feedforward, the closed-loop vector field is measurable in time, locally bounded,
and locally Lipschitz in the state near $\mathcal X$, uniformly in time.
It therefore admits a unique maximal Carath\'eodory
solution~\cite[Ch.~1, Sec.~1]{filippov1988differential}.
The source constraint \eqref{eq:source} places its initial error in the
first tube. Lemma~\ref{lem:containment} gives inclusion throughout the
first segment on the solution's interval of existence.

At each segment transition reached by the solution, continuity of the
actual state and the reference gives, by the preceding terminal inclusion
and \eqref{eq:interface},
\begin{equation}
\boldsymbol L\boldsymbol e(t_{\ell+1})
\le\boldsymbol\rho_{v_\ell,N}\le\boldsymbol\rho_{v_{\ell+1},0}.
\label{eq:interface_inclusion}
\end{equation}
Thus, the initial containment condition of Lemma~\ref{lem:containment}
holds for the next segment.
By induction, the tracking error remains in the tube along the entire path
for as long as the solution exists.
By \eqref{eq:candidate}, each such state lies in $\Omega_i\subseteq\mathcal X$,
its output in $\mathcal S_i\subseteq\mathcal F$, and its input in $\mathcal U$.
At a segment transition these bounds use the new segment's initial tube and
feedforward, as required by the right-continuous convention.

Compactness of $\mathcal X$ and $\mathcal U$,
together with the uniform disturbance bound,
gives a uniform bound on $\|\dot{\boldsymbol x}\|$ almost everywhere
in \eqref{eq:sys}.
If the maximal solution ended at $t_*<t_f$, it would have a limit in
$\mathcal X$. At a segment transition, closedness of the preceding terminal tube
and \eqref{eq:interface} place this limit's error in the next initial tube.
Neighborhood regularity then extends the solution with the applicable
segment's feedforward, contradicting maximality. The same derivative bound
and closedness give inclusion at $t_f$ using the last segment's terminal
values.

Finally, \eqref{eq:terminal} and the support bounds for the goal-set faces give
$t_f\le H$ and $\boldsymbol C\boldsymbol x_w(t_f)\in\mathcal T$.
\hspace*{\fill}~\QEDopen

\subsection{Extension to Feedback-Linearizable Nonlinear Systems}
\label{sec:nonlinear}
The construction extends to nonlinear systems that admit the following
feedback-linearized form.
Consider a feedback law
$\boldsymbol u=\boldsymbol\kappa(\boldsymbol x,\boldsymbol\nu)$
that yields the compensated dynamics
\begin{equation}
\dot{\boldsymbol x}
=\boldsymbol A\boldsymbol x+\boldsymbol B\boldsymbol\nu
+\boldsymbol D(\boldsymbol x)\boldsymbol w,
\qquad \boldsymbol p=\boldsymbol C\boldsymbol x
\label{eq:compensated_model}
\end{equation}
on $\mathcal X_r\times\mathcal V_0$, where
$\boldsymbol\nu\in\mathcal V_0$
is the virtual input and $\mathcal V_0$ is open.
The disturbance $\boldsymbol w$ is evaluated along the output
trajectory as specified in Section~\ref{sec:system_model}.
We retain the disturbance conditions of Assumption~\ref{ass:tube}
and assume $\boldsymbol D\in C^1(\mathcal O)$ and
$\boldsymbol\kappa\in C^1(\mathcal O\times\mathcal V_0)$
for an open neighborhood $\mathcal O$ of $\mathcal X_r$.

For tube propagation, choose each regional bound $\boldsymbol d_i$
to satisfy \eqref{eq:disturbance_faces} on $\Omega_i$ with
$\boldsymbol g_t(\boldsymbol x)
=\boldsymbol D(\boldsymbol x)
\boldsymbol w(\boldsymbol C\boldsymbol x,t)$.
To ensure that the physical input satisfies the actuator limits,
we restrict the virtual input in each region to a nonempty compact convex polytope
$\mathcal V_i\subseteq\mathcal V_0$ such that
\begin{equation}
\boldsymbol\kappa(\boldsymbol x,\boldsymbol\nu)\in\mathcal U
\quad
\forall(\boldsymbol x,\boldsymbol\nu)\in\Omega_i\times\mathcal V_i .
\label{eq:input_contract}
\end{equation}

In the planning constraints, we replace
$(\bar{\boldsymbol u},\mathcal U)$ with
$(\bar{\boldsymbol\nu},\mathcal V_i)$.
The resulting plan is executed using
\begin{equation}
\boldsymbol u=\boldsymbol\kappa\!\left(
\boldsymbol x,\bar{\boldsymbol\nu}
-\boldsymbol K(\boldsymbol x-\bar{\boldsymbol x})\right).
\label{eq:nonlinear_feedback}
\end{equation}
The resulting error dynamics retain the form \eqref{eq:error}.
Since $\boldsymbol D\in C^1(\mathcal O)$ and $\mathcal X_r$ is compact
and convex, $\boldsymbol D$ has a finite norm bound $M_D$ and Lipschitz
constant $L_D$ on $\mathcal X_r$.
Thus, $\boldsymbol g_t$ is measurable in time, bounded by $M_DW$,
and Lipschitz on $\mathcal X_r$ with constant
\begin{equation}
L_g\mathrel{:=}M_D L_w\|\boldsymbol C\|_2+L_D W.
\label{eq:nonlinear_disturbance_regularity}
\end{equation}
These bounds are uniform in time and over all admissible disturbances.
Under the assumptions and coefficient conditions of
Theorem~\ref{thm:robust} with these substitutions, the same containment,
interface, and continuation arguments establish the same closed-loop guarantees.

\section{Experiments}
\label{sec:experiments}

\begin{figure*}[t]
\centering
\includegraphics[width=.85\textwidth]{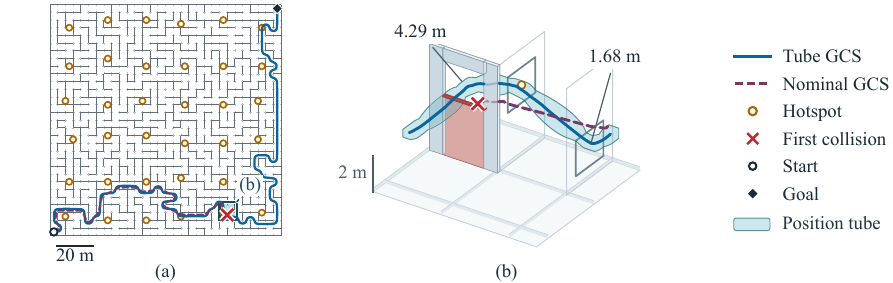}
\caption{A paired closed-loop trial in the Quadrotor $30\times30$ window maze.
(a) Top view of both trajectories and all 36 hotspot centers.
(b) Equal-scale oblique cutaway of the boxed area with window-center
heights and the shaded planned position tube. The cross marks the
quadrotor center at Nominal GCS's first collision with the highlighted
sill. Tube GCS avoids contact throughout.}
\label{fig:experiment-maze30}
\end{figure*}

The experiments evaluate the proposed planner's computational scalability and closed-loop safety under disturbances
across environments of varying complexity and systems of different
dimensions.
Collision-free polytopes and virtual-input boxes for the nonlinear examples
are prepared offline.
We run the experiments on a Linux server with eight CPU cores,
a memory limit of 32~GiB, and a time budget of 3600~s per run.
We refer to the proposed planner as Tube GCS.

\subsection{Computational Efficiency and Scalability}
\label{sec:experiment-runtime}

\textbf{Benchmarks:} The planar system follows
$\dot{\boldsymbol p}=\boldsymbol v,\ \dot{\boldsymbol v}=-0.5\boldsymbol v+\boldsymbol u+\boldsymbol w$,
where $\boldsymbol p,\boldsymbol v,\boldsymbol u,\boldsymbol w\in\mathbb R^2$.
The control input is constrained directly by $\boldsymbol u\in\mathcal U$.
Independently parameterized reference states and inputs allow nonzero reference dynamics
residuals, which are included in tube propagation.
Fig.~\ref{fig:experiments-planar} shows the four planar environments.
The polygonal benchmark adapts the two-dimensional example
accompanying~\cite{marcucci2023} at ten times the original scale.
The nine-room warehouse is inspired by the
Stochastic Nine Rooms environment~\cite[Sec.~6]{zikelic2023compositional}.
The Planar $10\times10$ and Planar $15\times15$ mazes adapt
the maze generator accompanying~\cite{marcucci2023} with 4-m cells.

The Quadrotor $15\times15$ benchmark extends the $15\times15$ maze with
6-m-high walls and windows at randomly selected heights between 1.5 and
4.5 m. A fixed-yaw nonlinear quadrotor navigates through these windows using
references reconstructed from position and yaw as flat
outputs~\cite{mellinger2011minimum}.
The quadrotor uses dynamic thrust extension~\cite[Sec.~2.4]{hauser1992nonlinear} and nominal flat-output
coordinates for tracking feedback and tube propagation.
In these coordinates, the compensated dynamics take the form
\eqref{eq:compensated_model} with virtual input $\boldsymbol\nu$.
Simulations integrate the nonlinear physical and controller dynamics.
The four planar environments use Gaussian disturbance hotspots, and the quadrotor
uses a Gaussian wind-acceleration field.

For the quadrotor, we construct a zero-centered shared snap box using
$10^5$ samples from the nominal acceleration--jerk domain, starting from
a half-width of $20\,\mathrm{m/s^4}$ per axis.
Adapting the sampling procedure in \cite[Sec.~VII-A.1]{wullt2025robust},
we repeatedly reduce by 1\% the half-width contributing most to the
largest normalized actuator-limit violation until every sample satisfies
the limits. The actuator-limit condition in \eqref{eq:input_contract} is checked
at the sampled nonlinear states.

In the order of Table~\ref{tab:experiment-runtime}, the task limits $H$
are 350, 120, 180, 600, and 750~s.
The corresponding fixed Tube GCS segment durations $T_v$ are
16, 4, 4, 4, and 4~s.

\textbf{Comparison methods:} PWL~\cite{chen2021scalable} plans
piecewise-linear paths and inflates obstacles with tracking-error bounds.
The MPC-based baseline adapts the approach in \cite{fan2022controller}
as a single full-horizon mixed-integer feasibility problem. It uses
discrete-time dynamics and ellipsoidal reachable-set bounds, with obstacle
constraints enforced at the planning nodes.
Both are evaluated on the four planar benchmarks, and the quadrotor
comparison uses PWL.

\textbf{Results:} Table~\ref{tab:experiment-runtime} reports online planning times.
PWL is faster on the first three planar benchmarks, but reaches time or memory
limits on the two $15\times15$ mazes. MPC likewise reaches resource limits on
both planar mazes. Tube GCS completes all five tasks within the
resource budgets, demonstrating favorable scalability across the evaluated
environment sizes and system dimensions.

\begin{table}[!t]
\caption{Online planning time (s)}
\label{tab:experiment-runtime}
\centering
\begin{tabular}{lrrr}
\toprule
Benchmark & Tube GCS (ours) & PWL & MPC\\
\midrule
Polygonal & 7.77 & 2.50 & 32.81\\
Nine-room & 15.32 & 1.83 & 4.10\\
Planar $10\times10$ & 6.97 & 3.15 & TO\\
Planar $15\times15$ & 18.42 & TO & MEM\\
Quadrotor $15\times15$ & 184.14 & MEM & ---\\
\bottomrule
\end{tabular}
\par\smallskip
TO denotes a timeout at the 3600 s budget, MEM a memory-limit exceedance, and --- an unevaluated combination.
\end{table}

\subsection{Closed-Loop Safety under Disturbances}
\label{sec:experiment-safety}

\begin{figure}[t]
\centering
\includegraphics[width=\columnwidth]{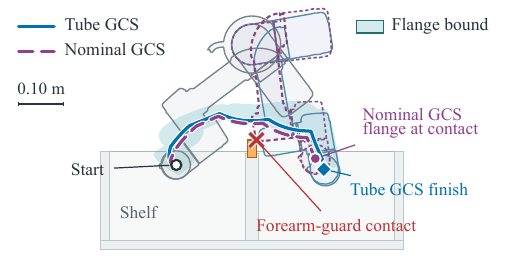}
\caption{Top view of a paired UR3 evaluation trial. Solid blue and dashed
purple show the flange trajectories from the common start (gray) to the
Tube GCS finish (blue) and Nominal GCS first collision (purple dot), respectively.
Shading bounds the planned tube's flange positions. The cross marks the
forearm--guard intersection.}
\label{fig:experiment-ur3}
\end{figure}

\textbf{Benchmarks:} We reuse the geometries of
Section~\ref{sec:experiment-runtime} with different disturbance fields, adding a larger Quadrotor
$30\times30$ window maze (Fig.~\ref{fig:experiment-maze30}) and a
six-DoF UR3 reaching task around a shelf (Fig.~\ref{fig:experiment-ur3}).

The reused benchmarks retain their task limits and Tube GCS
segment-duration settings.
The Quadrotor $30\times30$ and UR3 tasks have limits
$H=1000$~s and $H=15$~s, respectively.
Tube GCS uses 4-s segments for the larger quadrotor maze.
For UR3, both methods use candidate segment durations of 1 and 2~s.

Planar and quadrotor disturbances are $w_i(t)=a(\boldsymbol p(t))\xi_i(t)$,
with $a$ evaluated at the actual position and independent
$\xi_i\sim\operatorname{Unif}[-1,1]$ held for 2~s in the planar mazes and 0.5~s
elsewhere. Gaussian hotspots on a $0.03\,\mathrm{m/s^2}$ background are
centered at polygonal region overlaps, warehouse doorways, turns on a
topological shortest path in the planar mazes, and quadrotor windows.
Peak increments are $0.20\,\mathrm{m/s^2}$ in the polygonal and nine-room
maps and $0.25\,\mathrm{m/s^2}$ in the quadrotor mazes. The planar mazes
cap the combined increment at $0.85\,\mathrm{m/s^2}$.

The UR3 uses computed-torque compensation and fixed
proportional--derivative feedback in joint position--velocity coordinates.
We apply the same box-shrinking procedure to $10^5$ uniform state samples
per region, starting from zero-centered virtual-input boxes
$\mathcal V_i$ with a half-width of $20\,\mathrm{rad/s^2}$ per joint.
The actuator-limit condition in \eqref{eq:input_contract} is checked
at the sampled nonlinear states.

The UR3 receives external torques $\boldsymbol M(\boldsymbol q)\boldsymbol w$,
where $\boldsymbol q\in\mathbb R^6$ is the joint configuration and
$\boldsymbol M(\boldsymbol q)$ is the inertia matrix. Trials cover all 64 sign combinations
across the six joints in randomized order, with matched frequencies within each opposite
pair. Signs remain fixed within each trial, while component magnitudes are
drawn independently from $\operatorname{Unif}[9.8,10]\,\mathrm{rad/s^2}$ every 0.5~s.

\textbf{Comparison methods:} We compare Tube GCS with Nominal GCS, which
follows the planning method in \cite{marcucci2023}. It plans
with disturbance-free dynamics, omits error-tube propagation and
disturbance-dependent constraint tightening, and generates tracking
references via differential flatness.

We report 100 paired evaluation trials per benchmark, plus disturbance-free
checks. Within each pair, the two methods share feedback gains and
time-indexed disturbance draws. We integrate with
fourth-order Runge--Kutta steps of 0.01 s for the planar plants and
0.001 s for the nonlinear plants, with unclipped inputs.

\textbf{Results:} Both methods pass the disturbance-free cases. In
the disturbed trials, Nominal GCS records collisions on each of
the seven benchmarks (Table~\ref{tab:experiment-collision}), while
Tube GCS maintains closed-loop safety.

\begin{table}[t]
\caption{Collision frequency in paired trials with disturbances (\%)}
\label{tab:experiment-collision}
\centering
\begin{tabular}{lrr}
\toprule
Benchmark & Tube GCS (ours) & Nominal GCS\\
\midrule
Polygonal & 0 & 57\\
Nine-room & 0 & 39\\
Planar $10\times10$ & 0 & 10\\
Planar $15\times15$ & 0 & 38\\
Quadrotor $15\times15$ & 0 & 86\\
Quadrotor $30\times30$ & 0 & 82\\
UR3 & 0 & 21\\
\bottomrule
\end{tabular}
\end{table}

\section{Conclusion}
\label{sec:conclusion}

We formulated robust motion planning as a shortest-path problem over a graph
of convex sets. The formulation couples obstacle avoidance, state constraints, and actuator limits to a time-varying polyhedral tube whose propagation accounts
for bounded disturbances and reference dynamics residuals.
On low-dimensional benchmarks, our planner is competitive with
optimization-based baselines in runtime.
The maze benchmarks indicate favorable scalability for long-horizon planning in complex environments. The quadrotor and UR3 robot arm simulations illustrate the method's applicability to higher-dimensional systems.
The closed-loop simulations demonstrate safe execution under disturbances across all benchmarks.

\bibliographystyle{IEEEtran}
\bibliography{refs}

\begin{thebibliography}{10}
\providecommand{\url}[1]{#1}
\csname url@rmstyle\endcsname
\providecommand{\newblock}{\relax}
\providecommand{\bibinfo}[2]{#2}
\providecommand\BIBentrySTDinterwordspacing{\spaceskip=0pt\relax}
\providecommand\BIBentryALTinterwordstretchfactor{4}
\providecommand\BIBentryALTinterwordspacing{\spaceskip=\fontdimen2\font plus
\BIBentryALTinterwordstretchfactor\fontdimen3\font minus
  \fontdimen4\font\relax}
\providecommand\BIBforeignlanguage[2]{{%
\expandafter\ifx\csname l@#1\endcsname\relax
\typeout{** WARNING: IEEEtran.bst: No hyphenation pattern has been}%
\typeout{** loaded for the language `#1'. Using the pattern for}%
\typeout{** the default language instead.}%
\else
\language=\csname l@#1\endcsname
\fi
#2}}

\bibitem{lopez2019dynamic}
B.~T. Lopez, J.-J.~E. Slotine, and J.~P. How, ``Dynamic tube {MPC} for
  nonlinear systems,'' in \emph{Proc. Amer. Control Conf.}, 2019, pp.
  1655--1662.

\bibitem{fan2022controller}
C.~Fan, Z.~Qin, U.~Mathur, Q.~Ning, S.~Mitra, and M.~Viswanathan, ``Controller
  synthesis for linear system with reach-avoid specifications,'' \emph{IEEE
  Trans. Autom. Control.}, vol.~67, no.~4, pp. 1713--1727, 2022.

\bibitem{deits2015efficient}
R.~Deits and R.~Tedrake, ``Efficient mixed-integer planning for {UAVs} in
  cluttered environments,'' in \emph{Proc. IEEE Int. Conf. Robot. Autom.},
  2015, pp. 42--49.

\bibitem{singh2023feedback}
S.~Singh, B.~Landry, A.~Majumdar, J.-J. Slotine, and M.~Pavone, ``Robust
  feedback motion planning via contraction theory,'' \emph{Int. J. Robot.
  Res.}, vol.~42, no.~9, pp. 655--688, 2023.

\bibitem{chen2021scalable}
J.~Chen, J.~Li, C.~Fan, and B.~C. Williams, ``Scalable and safe multi-agent
  motion planning with nonlinear dynamics and bounded disturbances,'' in
  \emph{Proc. AAAI Conf. Artif. Intell.}, vol.~35, no.~13, 2021, pp.
  11\,237--11\,245.

\bibitem{marcucci2024}
T.~Marcucci, J.~Umenberger, P.~A. Parrilo, and R.~Tedrake, ``Shortest paths in
  graphs of convex sets,'' \emph{SIAM J. Optim.}, vol.~34, no.~1, pp. 507--532,
  2024.

\bibitem{marcucci2023}
T.~Marcucci, M.~Petersen, D.~von Wrangel, and R.~Tedrake, ``Motion planning
  around obstacles with convex optimization,'' \emph{Sci. Robot.}, vol.~8,
  no.~84, p. eadf7843, 2023.

\bibitem{natarajan2024implicit}
R.~Natarajan, C.~Liu, H.~Choset, and M.~Likhachev, ``Implicit graph search for
  planning on graphs of convex sets,'' in \emph{Proc. Robot.: Sci. Syst.},
  2024.

\bibitem{chen2026stlgcs}
Y.~Chen, A.~Hou, M.~Feng, X.~Yu, and X.~Yin, ``Signal temporal logic motion
  planning via graphs of convex sets,'' \emph{arXiv preprint arXiv:2605.23240},
  2026.

\bibitem{kurtz2023temporal}
V.~Kurtz and H.~Lin, ``Temporal logic motion planning with convex optimization
  via graphs of convex sets,'' \emph{IEEE Trans. Robot.}, vol.~39, no.~5, pp.
  3791--3804, 2023.

\bibitem{fliess1995flatness}
M.~Fliess, J.~L{\'e}vine, P.~Martin, and P.~Rouchon, ``Flatness and defect of
  non-linear systems: introductory theory and examples,'' \emph{Int. J.
  Control}, vol.~61, no.~6, pp. 1327--1361, 1995.

\bibitem{verhagen2026bundles}
J.~Verhagen, J.~Arrizabalaga, J.~Tumova, and Z.~Manchester, ``Graphs of
  trajectory bundles for nonlinear motion planning,'' \emph{arXiv preprint
  arXiv:2610.32365}, 2026.

\bibitem{decarli2026stlgcs}
N.~{De Carli}, G.~Marchesini, and D.~V. Dimarogonas, ``{STL-GCS}: A
  planner-controller framework for signal temporal logic via graphs of
  time-varying convex sets,'' \emph{arXiv preprint arXiv:2607.19196}, 2026.

\bibitem{herbert2017fastrack}
S.~L. Herbert, M.~Chen, S.~Han, S.~Bansal, J.~F. Fisac, and C.~J. Tomlin,
  ``{FaSTrack}: A modular framework for fast and guaranteed safe motion
  planning,'' in \emph{Proc. IEEE Conf. Decis. Control}, 2017, pp. 1517--1522.

\bibitem{csomayshanklin2025certificates}
N.~Csomay-Shanklin and A.~D. Ames, ``{B{\'e}zier} reachable polytopes:
  Efficient certificates for robust motion planning with layered
  architectures,'' in \emph{Proc. Amer. Control Conf.}, 2025, pp. 5052--5059.

\bibitem{csomayshanklin2024reachable}
N.~Csomay-Shanklin, W.~D. Compton, and A.~D. Ames, ``Dynamically feasible path
  planning in cluttered environments via reachable {B{\'e}zier} polytopes,'' in
  \emph{Proc. IEEE Int. Conf. Robot. Autom.}, 2025, pp. 1801--1807.

\bibitem{villanueva2024configuration}
M.~E. Villanueva, M.~A. M{\"u}ller, and B.~Houska, ``Configuration-constrained
  tube {MPC},'' \emph{Automatica}, vol. 163, p. 111543, 2024.

\bibitem{feng2019minmax}
X.~Feng, H.~Hu, M.~E. Villanueva, and B.~Houska, ``Min-max differential
  inequalities for polytopic tube {MPC},'' in \emph{Proc. Amer. Control Conf.
  (ACC)}, 2019, pp. 1170--1174.

\bibitem{castelan1993invariant}
E.~B. Castelan and J.-C. Hennet, ``On invariant polyhedra of continuous-time
  linear systems,'' \emph{IEEE Trans. Autom. Control}, vol.~38, no.~11, pp.
  1680--1685, 1993.

\bibitem{alaoui2026algebraic}
S.~B. Alaoui, E.~J. {Wafo Wembe}, and A.~Saoud, ``Algebraic characterization of
  time-varying set invariance,'' \emph{arXiv preprint arXiv:2611.03346}, 2026.

\bibitem{harwood2018affine}
S.~M. Harwood and P.~I. Barton, ``Affine relaxations for the solutions of
  constrained parametric ordinary differential equations,'' \emph{Optim.
  Control Appl. Methods}, vol.~39, no.~2, pp. 427--448, 2018.

\bibitem{hoffman1952}
A.~J. Hoffman, ``On approximate solutions of systems of linear inequalities,''
  \emph{J. Res. Nat. Bur. Stand.}, vol.~49, no.~4, pp. 263--265, 1952.

\bibitem{dai2024certified}
H.~Dai, A.~Amice, P.~Werner, A.~Zhang, and R.~Tedrake, ``Certified polyhedral
  decompositions of collision-free configuration space,'' \emph{Int. J. Robot.
  Res.}, vol.~43, no.~9, pp. 1322--1341, 2024.

\bibitem{filippov1988differential}
A.~F. Filippov, \emph{Differential Equations with Discontinuous Righthand
  Sides}.\hskip 1em plus 0.5em minus 0.4em\relax Springer Netherlands, 1988.

\bibitem{zikelic2023compositional}
{\fontencoding{T1}\selectfont\DJ}.~\v{Z}ikeli\'{c}, M.~Lechner, A.~Verma,
  K.~Chatterjee, and T.~Henzinger, ``Compositional policy learning in
  stochastic control systems with formal guarantees,'' in \emph{Adv. Neural
  Inf. Process. Syst.}, vol.~36, 2023, pp. 47\,849--47\,873.

\bibitem{mellinger2011minimum}
D.~Mellinger and V.~Kumar, ``Minimum snap trajectory generation and control for
  quadrotors,'' in \emph{Proc. IEEE Int. Conf. Robot. Autom.}, 2011, pp.
  2520--2525.

\bibitem{hauser1992nonlinear}
J.~Hauser, S.~Sastry, and G.~Meyer, ``Nonlinear control design for slightly
  non-minimum phase systems: Application to {V/STOL} aircraft,''
  \emph{Automatica}, vol.~28, no.~4, pp. 665--679, 1992.

\bibitem{wullt2025robust}
B.~Wullt, J.~K{\"o}hler, P.~Mattsson, M.~Norrl{\"o}f, and T.~B. Sch{\"o}n,
  ``Robust convex model predictive control with collision avoidance guarantees
  for robot manipulators,'' \emph{IEEE Trans. Control Syst. Technol.}, vol.~34,
  no.~5, pp. 2909--2916, 2026.

\end{thebibliography}

\end{document}